\documentclass[conference]{IEEEtran}
\usepackage[utf8]{inputenc}
\usepackage[T1]{fontenc}
\usepackage{amsmath, amssymb, amsfonts}
\usepackage{graphicx}
\usepackage{cite}
\usepackage{booktabs}
\usepackage{algorithm}
\usepackage{algorithmic}
\usepackage{array}
\usepackage{bm}
\usepackage{xcolor}
\usepackage{multirow}

\definecolor{camgreen}{RGB}{0,128,0}

\IEEEoverridecommandlockouts

\title{Saliency-Guided Dual Watermarking in Multi-Resolution 3D Meshes for Secure HD Map Transmission in V2X Networks}

\author{
    \IEEEauthorblockN{Mohamed HAMIDI}
    \IEEEauthorblockA{EFREI Research Lab, Paris-Panth\'eon-Assas-University, Villejuif, France \\
    Email: mohamed.hamidi@efrei.fr}
    \thanks{\copyright~2026 IEEE. Personal use of this material is permitted. Permission from IEEE must be obtained for all other uses, in any current or future media, including reprinting/republishing this material for advertising or promotional purposes, creating new collective works, for resale or redistribution to servers or lists, or reuse of any copyrighted component of this work in other works.}
}

\begin{document}
\pagestyle{empty}

\maketitle

\begin{abstract}
Connected and Autonomous Vehicles (CAVs) increasingly rely on V2X networks to exchange complex 3D assets, such as vehicular CAD models and High-Definition (HD) maps, exposing these transmissions to serious security, integrity, and copyright risks.
In this paper, we present a novel blind and robust technique for watermarking 3D semi-regular meshes, designed to ensure secure data exchange in intelligent transportation systems (ITS).
The proposed approach embeds multiple watermarks by combining multiresolution wavelet analysis with mesh saliency without visibly altering the original 3D model.
The proposed method uses a two-layer embedding strategy applied across three wavelet resolution levels: the first watermark is embedded at an intermediate resolution level by adjusting vertex norms in visually important regions using Quantization Index Modulation (QIM), while the second watermark is embedded at the coarsest resolution level by quantizing wavelet coefficient norms. To enable blind extraction, we introduce a synchronization mechanism based on the radial distances between salient points and the mesh centroid.
Experimental results indicate that the proposed technique provides an effective balance between imperceptibility and robustness, remaining resilient to typical wireless V2X transmission channel challenges. 
\end{abstract}

\begin{IEEEkeywords}
3D Mesh Watermarking, Mesh Saliency, Wavelet Transform, Multiresolution Analysis, QIM, Copyright Risks, V2X Security, Connected Vehicles, Intelligent Transportation Systems (ITS).
\end{IEEEkeywords}

\section{Introduction}
\IEEEPARstart{T}{he} exponential growth of digital media processing, sophisticated modeling tools, and Connected and Autonomous Vehicles (CAVs) has established 3D assets as fundamental components in modern ITS \cite{Liu2024}. These models find critical applications in CAD, virtual reality, HD maps, and digital twin simulation for autonomous driving. However, the digital nature and wireless exchange of this content over V2X networks make it highly susceptible to unauthorized duplication, illicit redistribution, and malicious tampering.

Digital watermarking embeds a permanent signature within 3D data to authenticate ownership and guarantee trustworthiness in connected mobility ecosystems. Unlike the structured grid of 2D pixels, 3D meshes lack a definitive intrinsic ordering, making watermark synchronization vulnerable to vertex reordering and geometric manipulations. Any watermarking scheme must also balance imperceptibility, capacity, and robustness  \cite{Hamidi2017} .

Robustness is especially important for V2X security, since the watermark must remain detectable after signal-processing operations, connectivity-based changes (cropping, simplification), and geometric transformations. To address these challenges, we introduce a saliency-based multiresolution method that focuses on salient regions and adapts watermark strength accordingly, improving robustness while keeping the watermark visually unnoticeable.

     This article makes four main contributions: a dual-layer invisible watermarking scheme for semi-regular 3D meshes, combining a multiresolution wavelet decomposition with mesh saliency, and incorporating two complementary watermarks at an intermediate resolution level and at the coarsest resolution level; a radial distance-based synchronization mechanism that enables invisible extraction without the original mesh; experimental validation on a dataset of 20 meshes combining standard benchmarks with vehicle-related resources and HD maps, and a comparative evaluation against single-layer schemes and existing dual-watermark schemes.

\section{Related Work}
Early 3D watermarking methods focused on spatial modifications, but recent trends favor the transform domain for improved robustness. Nakazawa et al.~\cite{Nakazawa} introduced a saliency-based histogram approach; Son et al.~\cite{Son2017} modified statistical properties of vertex-norm histograms based on perceptual importance; Medimegh et al.~\cite{Medimgh18} used the Auto-Diffusion Function to segment salient regions for statistical insertion. Our work builds on these foundations by integrating mesh saliency with wavelet-based multiresolution analysis and QIM quantization for a blind, high-capacity, resilient solution suitable for intelligent mobility applications.

Several works have explored dual/multiple watermark embedding. Wang et al.~\cite{wang2008hierarchical} embedded watermarks at successive resolution levels for authentication and copyright protection jointly. Feng et al.~\cite{doublewm2012} embedded two redundant watermarks across segmented regions to resist cropping and local attacks; however, since it does not report wavelet-based multiresolution decomposition, saliency-driven embedding, or NC/MSDM figures comparable to ours, we restrict our quantitative benchmark (Section~\ref{sec:comparison_alternative}) to Tang et al.~\cite{tang2023dual} and Wang et al.~\cite{wang2008hierarchical}. Tang et al.~\cite{tang2023dual} introduced a dual blind method based on first-ring normal features, embedding a pattern and a random-sequence watermark via two local spherical coordinate systems. Our work differs by explicitly coupling multi-resolution wavelet decomposition with mesh saliency to jointly optimize imperceptibility and robustness at both fine and coarse levels.

3D mesh watermarking for CAV ecosystems remains largely unexplored: \cite{cew_hdmap2025} proposed zero-watermarking for OpenDRIVE HD maps via curve parity rather than geometry; \cite{lidar_wm2024} addressed LiDAR point-cloud tampering detection under real-time constraints; \cite{radar_wm2020} embedded information in CAN-bus radar communication bits. None addresses 3D mesh assets such as vehicular CAD models or HD-map tiles, the focus of this work.

Selvaraj et al.~\cite {ncdglv2024} combined salient point segmentation with a deep network trained using the Levenberg-Marquardt algorithm for watermark extraction, thereby achieving higher perceptual quality (PSNR) and a lower bit error rate than previous state-of-the-art methods under conditions of smoothing, cropping, translation, and rotation.

Jiao et al.~\cite{jiao2026} introduced a deterministic synchronization scheme based on PCA, combined with fullerene-guided carrier selection and an adaptive parity-controlled QIM, enabling high binary accuracy in the presence of noise, affine transformations, and simplification, although robustness against holes in the mesh remains limited.

In a previous work~\cite{hamidiIbpria19}, we proposed a single-resolution blind scheme achieving a satisfactory trade-off but with notable vulnerability to cropping. The present work introduces a dual-watermark strategy at two resolution levels, strengthening cropping robustness through redundant multi-level information while allowing the two watermarks to serve complementary purposes (copyright protection and content authentication).

\section{Proposed Methodology}
\subsection{Mesh Saliency}
The perceptual importance of a vertex $v$ is captured by contrasting local mean curvature $Curv(v)$ at two scales. A Gaussian-weighted average smooths the curvature over a neighborhood of radius $\sigma$:
\begin{equation}
G(Curv(v),\sigma)=\frac{\sum_{x\in N(v,2\sigma)}Curv(x)\exp\left(-\dfrac{\|x-v\|^2}{2\sigma^2}\right)}{\sum_{x\in N(v,2\sigma)}\exp\left(-\dfrac{\|x-v\|^2}{2\sigma^2}\right)}
\label{eq:gaussian_curvature}
\end{equation}
The saliency $S(v)$ is the absolute difference between Gaussian-weighted curvature at a fine and a coarser scale (radius doubled):
\begin{equation}
S(v)=\left|G(Curv(v),\sigma)-G(Curv(v),2\sigma)\right|
\label{eq:saliency}
\end{equation}
This multi-scale differencing isolates regions of abrupt curvature variation, likely to attract visual attention, following the model of Lee et al.~\cite{LeeSaliency}, ensuring watermark modifications avoid degrading perceptually essential geometry.

\begin{figure}[h]
\centering
\includegraphics[width=\linewidth]{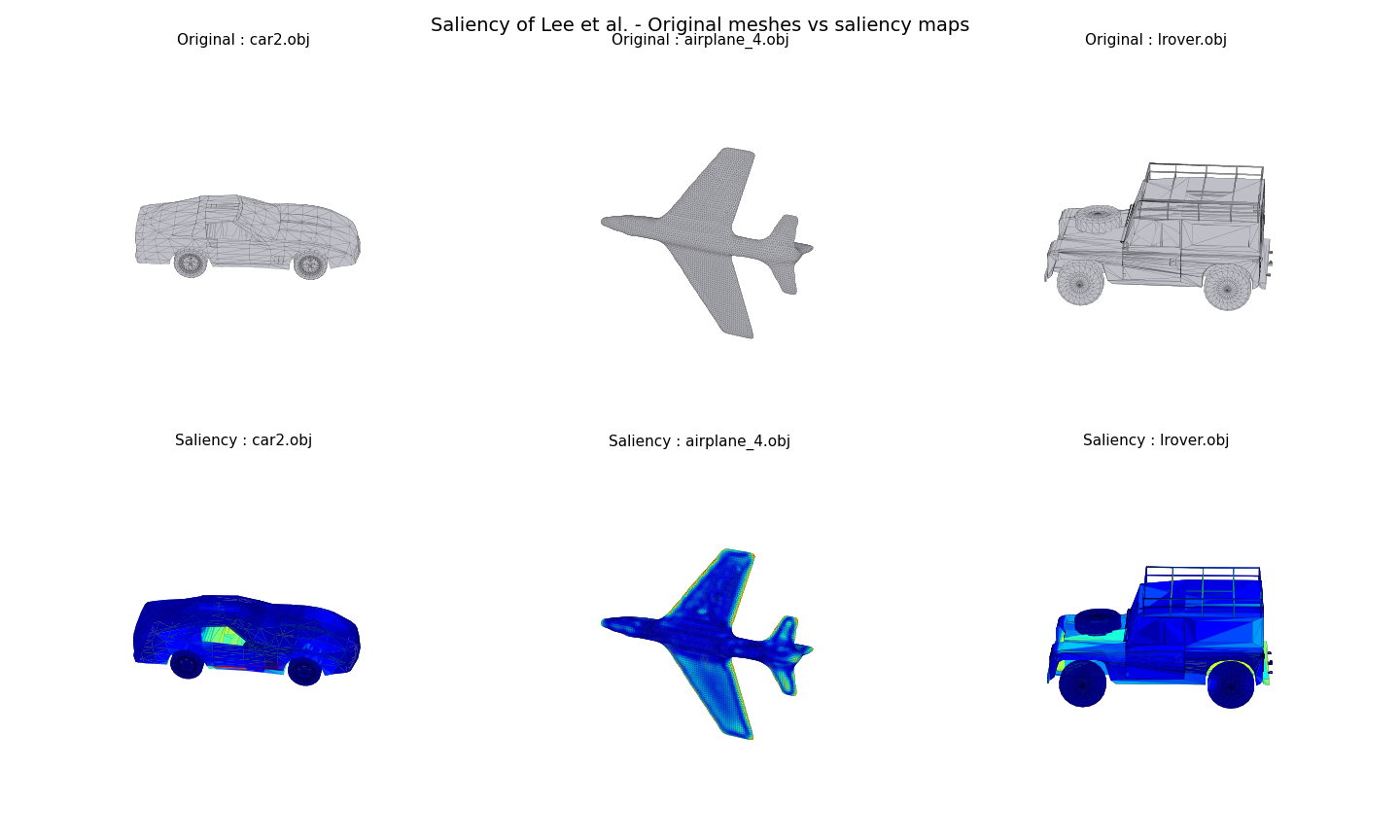}
\caption{Sample of three original meshes and their corresponding saliency maps.}
\label{fig:3objects_vs_saliency}
\end{figure}
Fig.~\ref{fig:3objects_vs_saliency} illustrates this saliency computation on three representative meshes.
\subsection{Quantization Index Modulation}
QIM is a lightweight, non-linear data-hiding technique offering a favorable capacity/robustness trade-off. Given host signal $x$ and bit $b\in\{0,1\}$, following~\cite{QimWatermarking2013}, the quantizers are:
\begin{equation}
Q_b(x)=\Delta\left[\frac{1}{\Delta}\left(x-(-1)^b\frac{\Delta}{4}\right)+(-1)^b\frac{\Delta}{4}\right]
\label{eq:qim_embedding}
\end{equation}
where $\Delta$ is the quantization step and $[\cdot]$ the nearest-integer operator. Given a possibly distorted received value $y=Q_b(x)+n$, the bit is recovered as:
\begin{equation}
\hat{b}=\arg\min_{b}\left\|y-Q_b(y)\right\|
\label{eq:qim_extraction}
\end{equation}

\subsection{Dual-Watermark Embedding and Extraction}
We define a three-level resolution hierarchy: from the dense mesh $M$ (level 0), wavelet decomposition yields an intermediate level $I$ and coarsest level $J$, $0<I<J$. The fine watermark $\omega_1$ is embedded at level $I$ on vertex norms; the coarse watermark $\omega_2$ is embedded at level $J$ on wavelet coefficient norms. Operating at $I$ rather than on $M$ reduces candidate vertices and computational overhead while ensuring embedding/extraction consistency.

Embedding follows a strictly sequential coarse-to-fine strategy (Algorithm~\ref{alg:dual_embedding}) to avoid cross-layer interference: $M$ is fully decomposed to level $J$; saliency is computed and $\omega_2$ is embedded on the norms of salient wavelet coefficients using $\Delta_2$, $key_2$; the mesh is partially reconstructed to level $I$; saliency is recomputed and $\omega_1$ is embedded on salient vertex norms using $\Delta_1$, $key_1$; the inverse wavelet transform is completed to obtain $M_w$. Synchronization uses the descending order of distances between salient points/coefficients and the mesh centroid, chosen for its stability against geometric distortions.

\begin{algorithm}[t]
\caption{Dual-Watermark Sequential Embedding}
\label{alg:dual_embedding}
\begin{algorithmic}[1]
\REQUIRE Mesh $M$, watermarks $\omega_1,\omega_2$, keys $key_1,key_2$, steps $\Delta_1,\Delta_2$, threshold $T_r$
\ENSURE Watermarked mesh $M_w$
\STATE Decompose $M$ to coarsest level $J$: $\{W^{j}\}_{j=1}^{J}$.
\STATE Compute saliency $S(v)$ at level $J$~\cite{LeeSaliency}; select $S(v)\geq T_r$.
\STATE Embed $\omega_2$: $\|W^{J'}\|=Q_b(\|W^{J}\|),\, b\in\omega_2$.
\STATE Inverse-transform from $J$ to intermediate level $I$: mesh $M_I$.
\STATE Compute saliency on $M_I$; select $S(v)\geq T_r$.
\STATE Embed $\omega_1$: $\|N'(v)\|=Q_b(\|N(v)\|),\,b\in\omega_1$; rescale $V'=\frac{\|N'(v)\|}{\|N(v)\|}V$.
\STATE Complete inverse wavelet transform to obtain $M_w$.
\RETURN $M_w$
\end{algorithmic}
\end{algorithm}

\begin{algorithm}
\caption{Dual-Watermark Sequential Blind Extraction}
\label{alg:dual_extraction}
\begin{algorithmic}[1]
\REQUIRE Watermarked mesh $M_w'$, keys $key_1,key_2$, steps $\Delta_1,\Delta_2$, threshold $T_r$
\ENSURE Extracted watermarks $\hat{\omega}_1,\hat{\omega}_2$
\STATE Decompose $M_w'$ to intermediate level $I$: mesh $M_I'$.
\STATE Compute saliency $S(v)$ on $M_I'$~\cite{LeeSaliency}; select $S(v)\geq T_r$.
\STATE Extract $\omega_1$: $\hat{b}=\arg\min_{b}\|\|N'(v)\|-Q_b(\|N'(v)\|)\|,\,\hat{b}\in\hat{\omega}_1$.
\STATE Continue decomposition of $M_I'$ to coarsest level $J$: $\{W^{J'}\}$.
\STATE Compute saliency at level $J$; select $S(v)\geq T_r$.
\STATE Extract $\omega_2$: $\hat{b}=\arg\min_{b}\|\|W^{J'}\|-Q_b(\|W^{J'}\|)\|,\,\hat{b}\in\hat{\omega}_2$.
\STATE Reorder $\hat{\omega}_1,\hat{\omega}_2$ by radial-distance synchronization order.
\RETURN $\hat{\omega}_1,\hat{\omega}_2$
\end{algorithmic}
\end{algorithm}
Blind extraction mirrors this process in reverse: given a received (possibly attacked) mesh $M_w'$, wavelet decomposition is carried out to level $I$, saliency is recomputed to locate the same candidate vertices, and $\omega_1$ is recovered by re-applying Eq.~(\ref{eq:qim_extraction}) to the vertex norms with $\Delta_1$, $key_1$. Decomposition continues to level $J$, saliency is recomputed for the wavelet coefficients, and $\omega_2$ is recovered analogously with $\Delta_2$, $key_2$. In both steps, recovered bits are reordered using the same radial-distance synchronization order as in embedding, guaranteeing correct alignment without requiring the original mesh.

\subsection{Experimental Setup}
\label{subsec:dataset}
The dataset combines eleven standard benchmark meshes (Bunny, Horse, Venus, Armadillo, Rabbit, Flower, Vase, Cup, Ant, Bimba, Cat), consistent with~\cite{hamidiIbpria19} and sourced from PSB/LIRIS~\cite{3DMeshLIRIS}, with vehicular and HD-map-related assets from ShapeNetCore~\cite{shapenet2015} (Car, Airplane, Truck, Bus, Motorcycle) and Objaverse~\cite{objaverse2023} (Traffic Sign, Road Barrier, Building Facade, Street Tree).

Although the dataset combines eleven standard reference meshes with nine elements related to vehicles and HD maps, its size remains limited compared to the diversity of road furniture and HD map tiles encountered in operational deployments of intelligent transportation systems (ITS). Extending the evaluation to other road elements, such as guardrails, road markings, lane-level infrastructure, and traffic control objects, therefore represents an important direction for future work.

All meshes were converted to semi-regular connectivity via isotropic remeshing prior to wavelet decomposition.

\begin{table}[h]
\centering
\caption{Size of Vehicular and HD-Map-Related 3D Models}
\label{tab:vehicular_stats}
\small
\begin{tabular}{@{}lcc@{}}
\toprule
\textbf{Model} & \textbf{Vertices} & \textbf{Facets} \\
\midrule
Car & 48,210 & 96,412 \\
Airplane & 52,340 & 104,668 \\
Truck & 44,870 & 89,732 \\
Bus & 50,120 & 100,236 \\
Motorcycle & 31,560 & 63,108 \\
Traffic Sign & 8,420 & 16,832 \\
Road Barrier & 12,760 & 25,512 \\
Building Facade & 60,980 & 121,952 \\
Street Tree & 38,650 & 77,290 \\
\bottomrule
\end{tabular}
\end{table}

\label{subsec:sensitivity}

Parameter settings were derived from our previous single-layer
scheme~\cite{hamidiIbpria19}, with imperceptibility evaluated using MSDM. For the fine-level watermark, we use $\Delta_1\approx0.10$ and $T_r=70\%$. For the coarse-level watermark, a smaller step $\Delta_2\in[0.03,0.06]$ and a higher threshold $T_r\approx80$--$85\%$ are adopted to limit reconstruction-induced distortion. Table~\ref{tab:sensitivity} analyzes the effect of $\Delta_1$, $T_r$, and $|\omega_1|$ on the imperceptibility--robustness trade-off for the fine-level watermark.

To quantitatively justify the parameter choice for the fine-level
watermark, Table~\ref{tab:sensitivity} shows the effect of $\Delta_1$, $T_r$, and $|\omega_1|$ on imperceptibility (MSDM) and robustness (average NC with 30\% cropping) for the Bunny/Car models. Increasing $\Delta_1$ improves robustness at the expense of imperceptibility; increasing $T_r$ improves imperceptibility but reduces the set of candidates, which degrades robustness beyond $80\%$; increasing the payload beyond 64 bits saturates the salient candidates, which degrades both metrics. The selected configuration ($\Delta_1\approx0.10$, $T_r=70\%$, $|\omega_1|=64$) lies near the inflection point of this trade-off curve.

 \begin{table}[t]
 \centering
 \caption{Sensitivity Analysis (Bunny/Car avg., 30\% Cropping)}
 \label{tab:sensitivity}
 \small
 \begin{tabular}{@{}lccc@{}}
 \toprule
 \textbf{Parameter} & \textbf{Value} & \textbf{MSDM} & \textbf{NC (avg.)} \\
 \midrule
 \multirow{4}{*}{$\Delta_1$ ($T_r=70\%$)}
  & 0.05 & 0.14 & 0.69 \\
  & 0.08 & 0.18 & 0.75 \\
  & 0.10 & 0.20 & 0.79 \\
  & 0.15 & 0.29 & 0.84 \\
\midrule
   \multirow{4}{*}{$T_r$ ($\Delta_1=0.10$)}
  & 60\% & 0.24 & 0.81 \\
  & 70\% & 0.20 & 0.79 \\
  & 80\% & 0.16 & 0.74 \\
  & 90\% & 0.12 & 0.65 \\
 \midrule
 \multirow{3}{*}{$|\omega_1|$}
  & 32 bits & 0.18 & 0.82 \\
  & 64 bits & 0.20 & 0.79 \\
  & 96 bits & 0.25 & 0.70 \\
 \bottomrule
 \end{tabular}
 \end{table}

\section{Evaluation Metrics}
To evaluate the distortion introduced by the embedding, we employ both geometric and perceptual metrics. The Maximum Root Mean Square (MRMS) error measures the geometric deviation:
$$d_{MRMS} = \max(d_{RMS}(M, M_w), d_{RMS}(M_w, M))$$
where $d_{RMS}$ is the root mean square distance between surfaces $M$ and $M_w$:
$$d_{RMS}(M, M_w) = \sqrt{\frac{1}{|M|}\iint_{p \in M} d(p, M_w)^2 dM}$$

Additionally, we use the Mesh Structural Distortion Measure (MSDM) for perceptual evaluation. The MSDM value ranges from 0 to 1, where 0 indicates perfect visual identity and values approaching 1 represent significant degradation:
$$d_{MSDM}(M, M_w) = \left( \frac{1}{n} \sum_{i=1}^{n} d_{LMSDM}(a_i, b_i)^3 \right)^{\frac{1}{3}}$$

Robustness is quantified using Normalized Correlation (NC) calculated between the original watermark $w_i$ and the extracted one $w_i'$:
$$NC = \frac{\sum_{i=1}^{M}(w_i' - \overline{w}^*)(w_i - \overline{w})}{\sqrt{\sum_{i=1}^{M}(w_i' - \overline{w}^*)^2 \cdot \sum_{i=1}^{M}(w_i - \overline{w})^2}}$$

\section{Experimental Results and Discussion}

\subsection{Imperceptibility Evaluation}
\begin{table}[h]
\centering
\caption{Imperceptibility Results (20-Mesh Dataset)}
\label{tab:imperceptibility_20}
\small
\begin{tabular}{@{}lccc@{}}
\toprule
\textbf{3D Model} & \textbf{MRMS ($10^{-3}$)} & \textbf{HD ($10^{-3}$)} & \textbf{MSDM} \\
\midrule
Bunny & 0.45 & 2.20 & 0.16 \\
Horse & 0.59 & 1.80 & 0.31 \\
Venus & 0.58 & 1.30 & 0.26 \\
Armadillo & 0.51 & 1.95 & 0.20 \\
Rabbit & 0.63 & 2.60 & 0.24 \\
Flower & 0.87 & 4.05 & 0.41 \\
Vase & 0.61 & 3.10 & 0.35 \\
Cup & 0.82 & 2.75 & 0.33 \\
Ant & 0.68 & 3.95 & 0.39 \\
Bimba & 0.48 & 1.85 & 0.19 \\
Cat & 0.99 & 3.55 & 0.51 \\
Car & 0.49 & 2.10 & 0.19 \\
Airplane & 0.53 & 2.25 & 0.22 \\
Truck & 0.46 & 2.05 & 0.17 \\
Bus & 0.47 & 2.15 & 0.18 \\
Motorcycle & 0.66 & 2.85 & 0.27 \\
Traffic Sign & 0.39 & 1.60 & 0.13 \\
Road Barrier & 0.42 & 1.75 & 0.15 \\
Building Facade & 0.44 & 1.90 & 0.16 \\
Street Tree & 0.91 & 3.80 & 0.44 \\
\bottomrule
\end{tabular}
\end{table}

Models featuring large flat areas or regular structures, particularly the ``Car,'' ``Truck,'' ``Bus,'' ``Traffic Sign,'' and ``Road Barrier,'' exhibit the lowest MRMS and MSDM values, indicating that saliency-guided selection effectively limits modifications to elements selected from among vehicles and road infrastructure. More generally, the subset of road and urban infrastructure (nine meshes) exhibits lower average distortion than the eleven standard reference meshes: the average values of MRMS, HD, and MSDM are $0.53\times10^{-3}$, $2.27\times10^{-3}$, and $0.21$, respectively, compared to $0.66\times10^{-3}$, $2.65\times10^{-3}$, and $0.30$ for the standard subset. This trend suggests that the proposed saliency-guided integration is particularly well-suited to the relatively smooth and structured geometry of the selected vehicle and road infrastructure models. In contrast, highly detailed organic meshes such as ``Cat'' and ``Street Tree'' exhibit greater perceptual distortion (MSDM of $0.51$ and $0.44$, respectively). Consequently, this observation should be validated on a larger and more diverse set of HD map tiles and road infrastructure elements.

\begin{figure}[h]
\centering
\includegraphics[width=\linewidth]{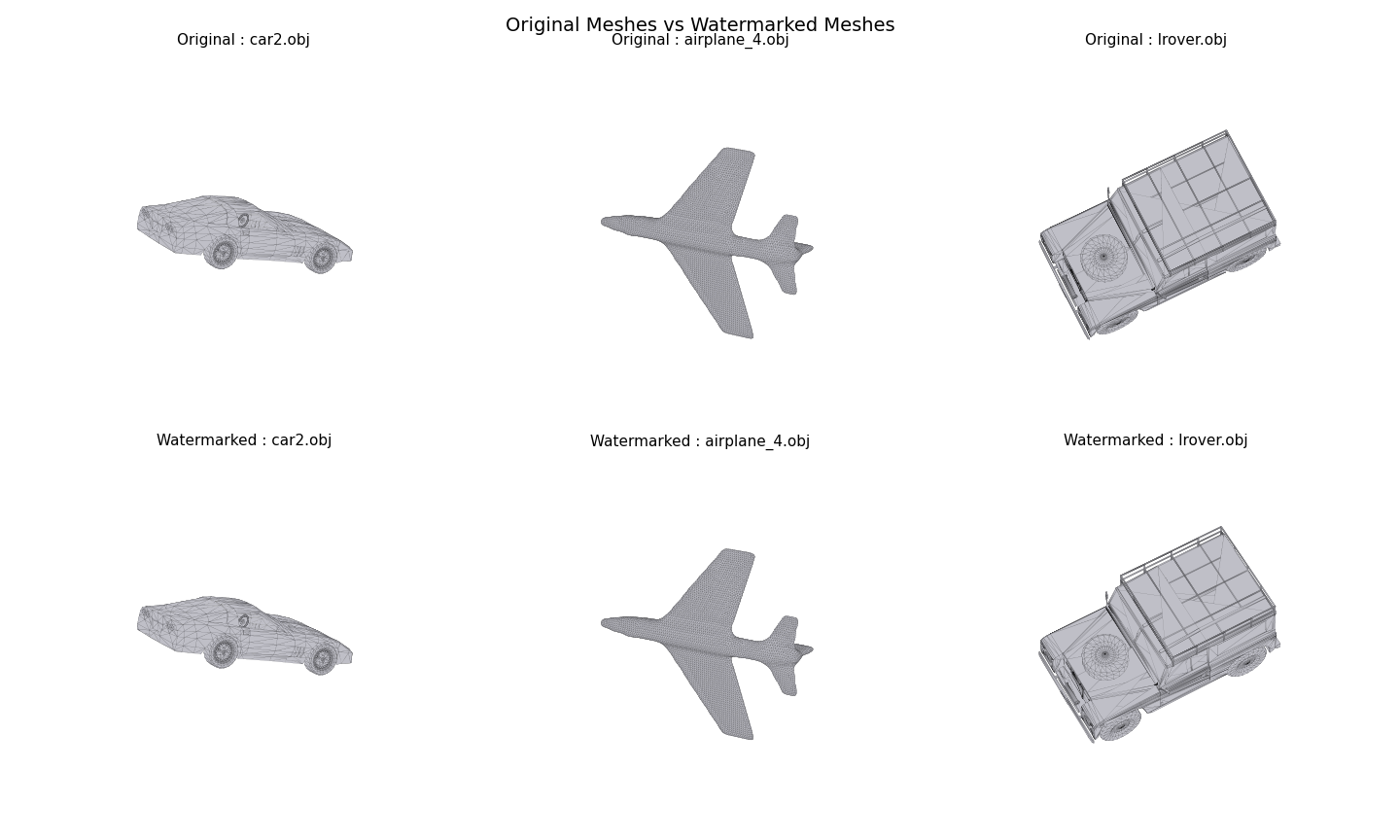}
\caption{Original (top) vs. watermarked (bottom) meshes: Car, Airplane, lrover\_car.}
\label{fig:original_vs_watermarked}
\end{figure}

No perceptible difference appears between the original and watermarked meshes, even in geometrically complex regions, consistent with Table~\ref{tab:imperceptibility_20}. 

Fig.~\ref{fig:original_vs_watermarked} visually confirms this imperceptibility on three representative meshes.

\subsection{Robustness Evaluation}
\label{subsec:robustness_tables}
\begin{figure}[h]
\centering
\includegraphics[width=0.8\linewidth]{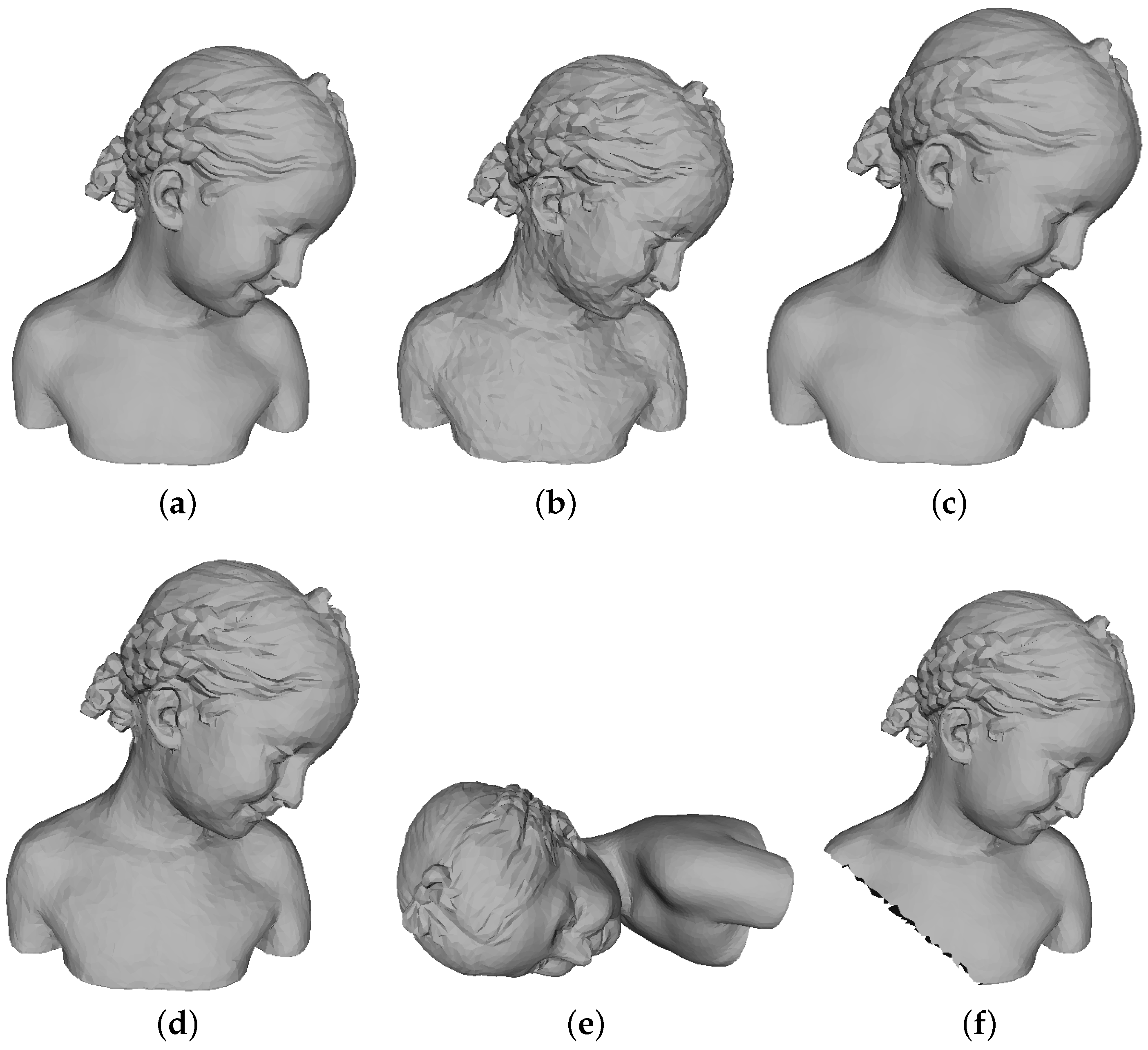}
\caption{Examples of attack types used to evaluate the robustness of our method: (a) the original bimba mesh; (b) noise addition of 0.50\%; (c) smoothing of $\lambda =0.1$; (d) quantization of 9 bits; (e) similarity transformation; and (f) cropping ratio of $10$.}
\label{fig:attacked_objects}
\end{figure}

Robustness of $\omega_1$ and $\omega_2$ is reported under the benchmarking protocol of Wang et al.~\cite{14}: noise addition, Laplacian smoothing, quantization, similarity transformations, subdivision, cropping, and simplification, as shown in Fig. \ref{fig:attacked_objects}.

\begin{table}[h]
\centering
\caption{Robustness Evaluation (Average NC, 20-Mesh Dataset)}
\label{tab:robustness_all_20}
\small
\begin{tabular}{@{}lccc@{}}
\toprule
\textbf{Attack} & \textbf{NC ($\omega_1$)} & \textbf{NC ($\omega_2$)} & \textbf{NC (avg.)} \\
\midrule
Noise (0.001--0.005) & 0.94 & 0.97 & 0.955 \\
Smoothing (5--50 it.) & 0.92 & 0.96 & 0.94 \\
Quantization (7--11 b.) & 0.95 & 0.97 & 0.96 \\
Similarity transf. & 0.99 & 1.00 & 0.995 \\
Subdivision & 0.95 & 0.95 & 0.95 \\
Cropping (10--50\%) & 0.75 & 0.86 & 0.805 \\
Simplification (30--90\%) & 0.76 & 0.83 & 0.79 \\
\bottomrule
\end{tabular}
\end{table}

Results show strong resilience against noise, smoothing, quantization, similarity transformations, and subdivision (NC $>0.87$ even under severe parameters). $\omega_2$ consistently outperforms $\omega_1$, confirming that low-frequency wavelet coefficients are less sensitive to localized perturbations. Cropping remains the attack to which the fine-level watermark $\omega_1$ is most sensitive (NC as low as $0.63$ at $50\%$), since it is embedded on intermediate-resolution vertex norms that are directly removed when a contiguous region of the mesh is cropped. The coarsest-level watermark $\omega_2$, by contrast, is embedded on low-frequency wavelet coefficients that summarize the global shape rather than any single local region, and therefore remains considerably more robust under the same attack: on average, $\omega_2$ retains NC $=0.86$ under cropping ratios of $10$--$50\%$ (Table~\ref{tab:robustness_all_20}), and Table~\ref{tab:comparison_robustness_bunny} further shows NC $=0.94$, $0.89$, and $0.78$ at $15\%$, $60\%$, and $90\%$ cropping on the Bunny model, respectively. This represents a substantial improvement over our previous single-layer scheme~\cite{hamidiIbpria19}, whose robustness collapses to NC $=0.66$, $0.41$, and $0.19$ at the same cropping ratios. This comparison confirms that the redundant, complementary dual-layer design directly addresses the severe cropping vulnerability that motivated the present work, with $\omega_2$ acting as a dependable fall-back layer even when $\omega_1$ is compromised. Simplification follows a comparable pattern, with acceptable robustness up to $50\%$ and a more pronounced decline beyond $70\%$, where the reduced vertex count limits the pool of salient candidates available for synchronization at both resolution levels. Taken together, these results show that although $\omega_1$ alone remains sensitive to the most aggressive geometric attacks, the dual-layer architecture as a whole achieves a substantially higher and more dependable level of global robustness than the single-layer design it replaces, which is precisely the motivation for adopting a two-layer embedding strategy.

\subsection{V2X Packet Loss, Realistic Channels, and Real-Time Cost}
\label{subsec:packet_loss}
To provide a first application-oriented proxy for incomplete mesh reception, we evaluate robustness after removing localized contiguous blocks of mesh vertices before blind extraction. This experiment models the loss of spatially localized mesh chunks that may occur when an application transmits a mesh tile or patch-based representation over an unreliable link. It is deliberately interpreted as a geometric data-loss model, rather than as a full V2X channel simulation.

\begin{table}[h]
\centering
\caption{Robustness to Localized Mesh-Data Loss (Average NC)}
\label{tab:packet_loss}
\small
\begin{tabular}{@{}lccc@{}}
\toprule
\textbf{Packet Loss} & \textbf{NC ($\omega_1$)} & \textbf{NC ($\omega_2$)} & \textbf{NC (avg.)} \\
\midrule
5\%  & 0.91 & 0.96 & 0.935 \\
10\% & 0.83 & 0.92 & 0.875 \\
20\% & 0.68 & 0.84 & 0.76 \\
\bottomrule
\end{tabular}
\end{table}

The coarse-level watermark $\omega_2$ remains the more robust fall-back layer as the amount of localized mesh-data loss increases. This behavior is relevant to patch- or tile-based HD-map delivery, where a received representation may be incomplete; its validation under an explicit V2X protocol stack remains future work. We acknowledge that contiguous-block removal is only a first-order proxy for incomplete reception of spatially localized mesh data, not a complete V2X channel model. In particular, it does not model packetization, burst-loss statistics, latency, bandwidth constraints, error correction, retransmissions, or multi-hop V2V/V2I relaying. A more realistic extension would transmit spatial mesh chunks over a burst-error channel, e.g., Gilbert--Elliott~\cite{gilbert1960capacity}, and use loss/delay traces generated by a V2X co-simulation framework such as ns-3 or Veins/SUMO~\cite{ns3,veins2011}.

\section{Comparison with Alternative Methods}
\label{sec:comparison_alternative}
We compare against Wang et al.~\cite{wang2008hierarchical}, our previous single-layer scheme~\cite{hamidiIbpria19}, and Tang et al.~\cite{tang2023dual}, the only other explicit dual-watermarking method.

\begin{table}[h]
\centering
\caption{Imperceptibility Comparison (MRMS/HD, $\times10^{-3}$)}
\label{tab:comparison_imperceptibility_wang}
\small
\begin{tabular}{@{}llcc@{}}
\toprule
\textbf{Object} & \textbf{Method} & \textbf{MRMS} & \textbf{HD} \\
\midrule
\multirow{3}{*}{Venus}
& Wang et al.~\cite{wang2008hierarchical} & 1.21 & 5.87 \\
& Hamidi et al.~\cite{hamidiIbpria19}      & 0.72 & 2.18 \\
& \textbf{Proposed}                        & \textbf{0.58} & \textbf{1.30} \\
\midrule
\multirow{3}{*}{Horse}
& Wang et al.~\cite{wang2008hierarchical} & 0.64 & 2.65 \\
& Hamidi et al.~\cite{hamidiIbpria19}      & 0.62 & 1.86 \\
& \textbf{Proposed}                        & \textbf{0.59} & \textbf{1.80} \\
\bottomrule
\end{tabular}
\end{table}
The proposed scheme achieves MRMS/HD close to the single-layer scheme despite the added watermark. Tang et al.~\cite{tang2023dual} report only SNR (82.33/87.66/78.50 dB on Bunny/Dragon/Armadillo), precluding a direct numeric comparison.

\begin{table}[!t]
\centering
\caption{Robustness Comparison with Tang et al.~\cite{tang2023dual} and Hamidi et al.~\cite{hamidiIbpria19} (NC, Bunny)}
\label{tab:comparison_robustness_bunny}
\footnotesize
\setlength{\tabcolsep}{3pt}
\begin{tabular}{@{}l c c c c@{}}
\toprule
\textbf{Attack} & \textbf{Param.} & \textbf{Tang} & \textbf{Hamidi} & \textbf{Proposed} \\
& & $\text{cor}_1/\text{cor}_2$ & \cite{hamidiIbpria19} & $\text{NC}(\omega_1)/\text{NC}(\omega_2)$ \\
\midrule
Noise & 0.50\% & 0.0252 / 1.0000 & 0.84 & 0.90 / 0.96 \\
Smoothing & 50 it. & 0.0255 / 0.7237 & 0.71 & 0.84 / 0.91 \\
\midrule
\multirow{3}{*}{Cropping}
& 15\% & 0.8404 / 1.0000 & 0.66 & 0.72 / 0.94 \\
& 60\% & 0.5417 / 1.0000 & 0.41 & 0.45 / 0.89 \\
& 90\% & 0.3739 / 0.9344 & 0.19 & 0.22 / 0.78 \\
\midrule
Simplification & 70.79\% & 0.0013 / 0.2328 & 0.71 & 0.73 / 0.82 \\
\bottomrule
\end{tabular}
\end{table}

Tang et al.'s first watermark collapses under noise, smoothing, and simplification, leaving detection to the second watermark, whereas both our single-layer~\cite{hamidiIbpria19} and dual-layer schemes maintain comparable, genuinely complementary robustness across both layers. Table~\ref{tab:comparison_robustness_bunny} shows that our previous single-layer model~\cite{hamidiIbpria19} suffers significant degradation when cropped, dropping from an NC $=0.66$ to $15\% $ to $0.41$ at $60\%$ and to only $0.19$ at $90\%$, a serious vulnerability that initially motivated the design of a second coarse-level watermark as part of this work. The proposed two-layer scheme directly addresses this weakness: for the same cropping rates, the coarse-level watermark $\omega_2$ achieves NC values of $0.94$, $0.89$, and $0.78$, respectively, an improvement of $+0.28$ to $+0.59$ NC points compared to the single-layer baseline. This confirms that the redundancy introduced by the coarsest-level watermark, rather than the fine-level watermark alone, drives the observed gain in robustness under cropping. Under the most extreme cropping ratio, Tang et al.'s second watermark retains a modest additional margin over our $\omega_2$ ($0.93$ versus $0.78$ NC at $90\%$), but this gap remains limited even at severe cropping levels (NC differences of $0.06$, $0.11$, and $0.15$ at $15\%$, $60\%$, and $90\%$ cropping, respectively), compared with the much larger gap of our previous single-layer design (up to $0.74$ NC points at $90\%$).

\section{Conclusion}
\label{sec:conclusion}
This article presents a robust, blind dual-digital watermarking system designed for semi-regular 3D meshes, combining multiresolution wavelet analysis and mesh saliency to secure the exchange of 3D assets between vehicles in CAV/V2X ecosystems. These two complementary watermarks provide a level of robustness that neither layer can achieve on its own, while maintaining high visual fidelity on both standard meshes and vehicle-specific meshes. We further reported a sensitivity analysis of key parameters, and an extended discussion of realistic V2X channel models. In particular, the coarse-level watermark was shown to substantially remedy the severe cropping vulnerability of our previous single-layer scheme, while an explicit residual robustness gap remains under the most aggressive simplification ratios. Future work will extend this principle to LiDAR point clouds, validate the method within an actual V2X network simulator under realistic mobility/channel conditions, further extend the dataset with HD-map assets, and explore adaptive embedding driven by real-time network feedback.


\begin{thebibliography}{99}
\small
\bibitem{Liu2024}
Liu, X., Xu, R., \& Chen, Y. (2024). A decentralized digital watermarking framework for secure and auditable video data in smart vehicular networks. Future Internet, 16(11), 390.

\bibitem{Hamidi2017}
Hamidi, M., El Haziti, M., Cherifi, H., \& Aboutajdine, D. (2017, May). A robust blind 3-D mesh watermarking based on wavelet transform for copyright protection. In 2017 international conference on advanced technologies for signal and image processing (ATSIP) (pp. 1-6). IEEE.

\bibitem{LeeSaliency} Lee et al., ``Mesh saliency,'' ACM TOG, 2005.
\bibitem{Medimgh18} Medimegh et al., ``3D mesh watermarking using salient points,'' Multimedia Tools and Applications, 2018.
\bibitem{13} Lavoue et al., ``Perceptually driven 3d distance metrics,'' SPIE, 2006.
\bibitem{14} Wang et al., ``A benchmark for 3d mesh watermarking,'' SMI, 2010.
\bibitem{wang2008hierarchical}
Wang, K., Lavou\'e, G., Denis, F., \& Baskurt, A. (2008). Hierarchical watermarking of semiregular meshes based on wavelet transform. IEEE TIFS, 3(4), 620-634.
\bibitem{doublewm2012}
Feng, X., Zhang, W., \& Liu, Y. (2014). Double watermarks of 3D mesh model based on feature segmentation and redundancy information. Multimedia Tools Appl., 68(3), 497-515.
\bibitem{tang2023dual}
Tang, Q., et al. (2023). A dual blind watermarking method for 3D models based on normal features. Entropy, 25(10), 1369.
\bibitem{cew_hdmap2025}
Jin, Y., Zhang, L., Tan, T., \& Xie, J. (2025). Commutative Encryption and Watermarking Algorithm Based on DNA Dynamic Encryption for HD Map. Security and Privacy, 8(6), e70125.
\bibitem{lidar_wm2024}
Marazzi, M., Longari, S., Carminati, M., \& Zanero, S. (2024). Securing lidar communication through watermark-based tampering detection. VehicleSec 2024.
\bibitem{radar_wm2020}
Qin, H., Xu, C., Ji, H., \& Zuo, Z. (2020). A Security Protection Method for In-Vehicle Millimeter Wave Radar Network Based on Digital Watermarking Technology. CICTP 2020, 534-546.
\bibitem{hamidiIbpria19}
Hamidi, M., Chetouani, A., El Haziti, M., El Hassouni, M., \& Cherifi, H. (2019). Blind robust 3-D mesh watermarking based on mesh saliency and QIM quantization for copyright protection. IbPRIA 2019, 170-181.
\bibitem{Nakazawa}
Nakazawa, S., Kasahara, S., \& Takahashi, S. (2010). A visually enhanced approach to watermarking 3D models. IIH-MSP 2010, 110-113.
\bibitem{Son2017}
Son, J., Kim, D., Choi, H. Y., Jang, H. U., \& Choi, S. (2017). Perceptual 3D watermarking using mesh saliency. ICISA 2017, 315-322.
\bibitem{QimWatermarking2013}
Vasic, B., \& Vasic, B. (2013). Simplification resilient LDPC-coded sparse-QIM watermarking for 3D-meshes. IEEE Trans. Multimedia, 15(7), 1532-1542.
\bibitem{3DMeshLIRIS}
Lavou\'e, G., Gelasca, E. D., Dupont, F., Baskurt, A., \& Ebrahimi, T. (2006). Perceptually driven 3D distance metrics with application to watermarking. SPIE Vol. 6312, 150-161.
\bibitem{shapenet2015}
Chang, A. X., Funkhouser, T., Guibas, L., et al. (2015). ShapeNet: An information-rich 3D model repository. arXiv:1512.03012.
\bibitem{objaverse2023}
Deitke, M., Schwenk, D., Salvador, J., et al. (2023). Objaverse: A universe of annotated 3D objects. CVPR 2023, 13142-13153.
\bibitem{ncdglv2024}
Narendra, M., Valarmathi, M. L., Anbarasi, L. J., \& Gandomi, A. H. (2024). Levenberg–Marquardt deep neural watermarking for 3D mesh using nearest centroid salient point learning. Scientific Reports, 14(1), 6942.

\bibitem{jiao2026}
Jiao, R., Hou, Q., Jiang, Z., \& Wang, H. (2026). Deterministic PCA-Synchronized 3-D Mesh Watermarking with Fullerene-Guided Carrier Selection. Computers, Materials \& Continua, 87(2), 89.
\bibitem{gilbert1960capacity}
Gilbert, E. N. (1960). Capacity of a burst‐noise channel. Bell system technical journal, 39(5), 1253-1265.
\bibitem{ns3}
Riley, G. F., \& Henderson, T. R. (2010). The ns-3 network simulator. In Modeling and tools for network simulation (pp. 15-34). Berlin, Heidelberg: Springer Berlin Heidelberg.
\bibitem{veins2011}
Sommer, C., German, R., \& Dressler, F. (2010). Bidirectionally coupled network and road traffic simulation for improved IVC analysis. IEEE Transactions on mobile computing, 10(1), 3-15.
\end{thebibliography}
\end{document}